\documentclass[9pt,conference]{IEEEtran}
\IEEEoverridecommandlockouts
\usepackage{amsmath,amssymb,amsfonts}
\usepackage{algorithmic}
\usepackage{graphicx}
\usepackage{textcomp}
\usepackage{xcolor}
\usepackage[table]{xcolor}
\usepackage{xspace}
\usepackage{booktabs}  
\usepackage{pifont}
\usepackage[backend=biber,style=ieee,citestyle=numeric]{biblatex}
\newcommand{\method}{\textbf{GeoPrune}\xspace}
\newcommand{\takeaway}[1]{\vspace{2pt}\noindent\textbf{Takeaway.} \textit{#1}\vspace{2pt}}
\def\BibTeX{{\rm B\kern-.05em{\sc i\kern-.025em b}\kern-.08em
    T\kern-.1667em\lower.7ex\hbox{E}\kern-.125emX}}
\begin{document}

\title{GeoPrune: Task-Aware Training-Free Structured Head Pruning for Visual Geometry Transformers\\
\thanks{* Corresponding author: Wei Zhang. Email: wei.zhang@ust.hk}
% }

\author{\IEEEauthorblockN{Yipu Zhang$^{1}$, Jintao Cheng$^{1}$, Xiaohan Jiang$^{1}$, Lin Jiang$^{2}$, Chaojian Li$^{1}$, Jiang Xu$^{3}$ and Wei Zhang$^{1,*}$}
\IEEEauthorblockA{$^{1}$\textit{The Hong Kong University of Science and Technology} \\
$^{2}$\textit{Northeast University}\\
$^{3}$\textit{The Hong Kong University of Science and Technology (Guangzhou)}
}
% \and
% \and
% \and
% \and
% \and
}
}

\maketitle

\begin{abstract}
Feed-forward 3D reconstruction models such as the Visual Geometry Grounded Transformer (VGGT) use a single network to predict camera pose, depth, and point maps. 
However, their deployment has been constrained by the billion-scale parameter and quadratic complexity. Existing VGGT acceleration methods mainly reduce tokens or sparsify attention entries, while the redundancy and task-dependent roles of complete attention heads remain underexplored. We instead ask whether a frozen visual geometry transformer contains smaller, structurally executable subnetworks specialized for different geometric task sets. To investigate this question, we present \method, which instruments both frame and global attention with complete-head gates and treats the pretrained model as a frozen parent network of candidate geometric subnetworks. Using dense-model predictions as label-free task teachers, \method estimates task-aware gate Gauss-Newton matrices and applies shrinkage to preserve useful cross-head interactions while suppressing estimation noise. Given a target head retention ratio, \method directly selects a fixed-budget subnet through a normalized multi-task objective, producing subnetworks of different sizes without fine-tuning. With 50\% of heads retained, \method outperforms state-of-the-art methods at the corresponding retention setting by 5.93 percentage points on camera pose estimation and improves the point map estimation results by 43.5\%. Code will be available after acceptance.
\end{abstract}

\begin{IEEEkeywords}
Feed-forward 3D reconstruction, VGGT, structured pruning 
\end{IEEEkeywords}

\section{Introduction}

Feed-forward visual geometry models recover 3D scene structure from multiple images in a single forward pass. The Visual Geometry Grounded Transformer (VGGT) alternates frame and global attention to jointly predict camera poses, depth, and point maps~\cite{wang2025vggt}. However, its billion-scale parameter count and repeated attention operations impose substantial computational and memory costs, which constrain its deployment. Moreover, downstream applications do not always require all of these outputs. For example, PointWorld~\cite{huang2026pointworld} uses VGGT for camera pose initialization in robotic data annotation, while Prior Depth Anything~\cite{wang2025depth} uses VGGT's depth and confidence predictions for depth refinement. These costs and selective output requirements motivate identifying smaller subnetworks that preserve the predictions each application needs.

Existing VGGT acceleration methods reduce numerical precision, merge tokens, or sparsify attention~\cite{feng2026quantized,shen2026fastvggt,wang2026block}. Several studies further show that VGGT's sensitivity varies across tasks: FGQ~\cite{zhang2026not} reports different quantization sensitivity profiles across tasks, blocks, and channels, while HeSS~\cite{kim2026hess} identifies attention heads with different sensitivities to camera pose and point cloud errors. However, they generally keep every complete attention head active. Therefore, whether complete heads can be pruned from both frame and global attention to form smaller task-aware subnetworks remains unexplored.

Structured head pruning provides a useful perspective for studying this question. Prior studies have shown that Transformer heads contain substantial redundancy while some heads learn specialized functions~\cite{michel2019sixteen,voita2019analyzing}. Studies in mechanistic interpretability further show that a specific model behavior can often be attributed to a small subset of model components~\cite{elhage2021mathematical,conmy2023towards}. These findings motivate investigating whether VGGT contains shared and task-dependent computation. Moreover, removing complete heads keeps the pruned model dense, so it can run on standard hardware without sparse kernels. We therefore define a task-aware head subnetwork as a subset of complete attention heads that preserves a requested set of outputs from the frozen model. Extracting subnetworks for pose, depth, and point-map prediction allows us to identify the heads shared across tasks and those required by individual tasks, providing both compact execution paths and a clearer understanding of how VGGT supports multiple geometric outputs.

However, pruning heads from VGGT presents two linked challenges. First, selecting heads independently can overlook their interactions: heads with overlapping functions may have little effect when removed individually, yet removing them together can impair performance~\cite{kwon2022fast}. Second, estimating these interactions involves a trade-off between calibration cost and reliability. Using a few unlabeled input images to assess head removal keeps pruning inexpensive, but provides limited data for estimating a full interaction matrix, whose size grows quadratically with the number of heads. For covariance-based estimates, sampling noise becomes a concern when the number of heads is large relative to the calibration sample size~\cite{ledoit2004well}. The challenge is therefore to account for head interactions while keeping their estimation reliable and inexpensive. Moreover, training or fine-tuning a separate model for each task and budget would add further computational cost. These considerations motivate a training-free method that estimates the joint effect of head removal from a small calibration set and extracts subnetworks with a given number of retained heads.

To this end, we introduce \method, a training-free structured head pruning framework that places complete-head gates in both frame and global attention. Dense-model predictions provide label-free targets for pose, depth, and point-map fidelity losses. For each task, a gate-space generalized Gauss--Newton matrix models individual head sensitivities and interactions between heads removed together. We shrink the estimated matrix toward its diagonal to reduce interaction noise, then select a head subnetwork under a prescribed head budget. A normalized multi-task objective balances fidelity across the requested outputs. The retained heads can be packed into narrower query, key, value, and output projections, yielding a structurally smaller attention network with unchanged pretrained weights.
Experiments on VGGT demonstrate the effectiveness of this approach. At 50\% head retention, \method improves camera pose results by 5.93 percentage points and improves point map estimation results by 43.5\% relative to HeSS at the corresponding retention setting. We further measure end-to-end inference latency on 100-frame sequences, demonstrating that our method delivers \(1.63\times\) to \(1.80\times\) speedup over VGGT, and increasing to \(1.95\times\) to \(2.34\times\) when combined with SparseVGGT~\cite{wang2026block}.

Our main contributions are summarized as follows:
\begin{itemize}
    \item We formulate VGGT efficiency as task-aware structured head pruning. This formulation treats a frozen VGGT as a parent network containing candidate head subnetworks and considers complete heads across both frame and global attention.
    \item We introduce a label-free and training-free head pruning estimator based on gate-space generalized Gauss--Newton matrices. Our shrinkage formulation uses cross-head interactions while reducing the effect of noise from limited calibration data.
    \item We develop a fixed-budget selector that extracts subnetworks for individual geometric tasks or a requested combination of tasks. The selected subnetworks can be structurally packed for efficient execution without fine-tuning the original model.
    \item We evaluate the extracted subnetworks through end-to-end task accuracy, interaction-aware versus independent selection, cross-task subnetwork transfer, and measured hardware efficiency.
\end{itemize}

\section{Preliminaries}
\label{sec:circuit_formulation}

\begin{figure}
    \centering
    \includegraphics[width=\linewidth]{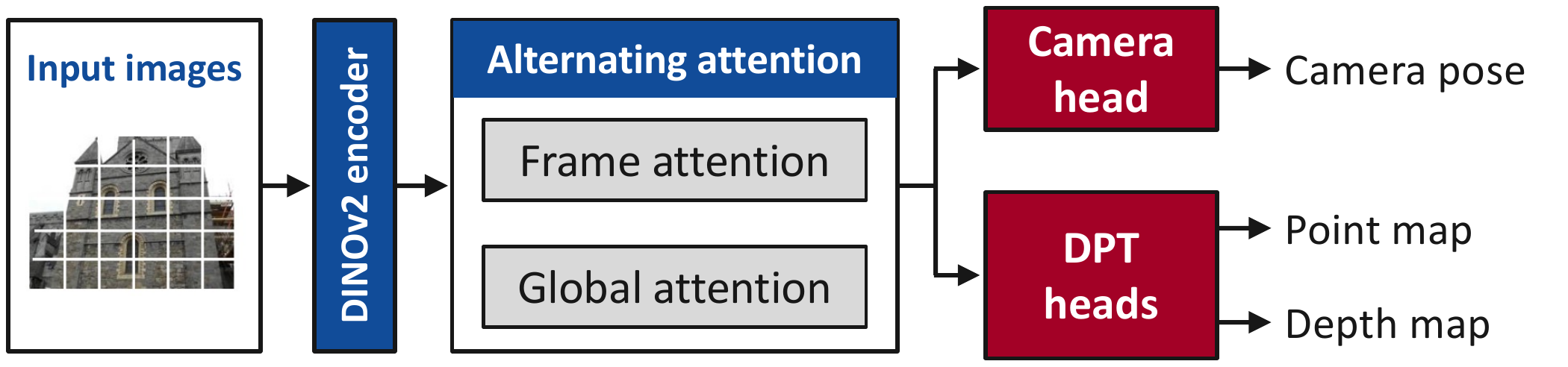}
    \caption{VGGT model structure.}
    \label{fig:vggt_structure}
    \vspace{-15pt}
\end{figure}

\textbf{Visual Geometry Grounded Transformer.} As shown in Fig.~\ref{fig:vggt_structure}, VGGT predicts camera pose, depth, and point maps from images $x = (I_v)_{v=1}^{V}$ of the same scene~\cite{wang2025vggt}. Its backbone alternates frame attention, which processes tokens within each image, and global attention, which exchanges information across views at a cost that grows quadratically with the number of views. We treat all attention heads in these layers as pruning candidates. With $L$ attention layers and $H_\ell$ heads in layer $\ell$, the model has $M = \sum_{\ell=1}^{L} H_\ell$ candidate heads.

\textbf{Head pruning formulation.} We prune complete heads with binary gates and keep all other components unchanged. Let $\delta_{\ell,h} \in \{0,1\}$ equal 1 when head $h$ in layer $\ell$ is removed. For input tokens $X_\ell$, the gated attention output is
\begin{equation}
A_\ell(X_\ell; \delta_\ell) = b_\ell^{O} + \sum_{h=1}^{H_\ell} (1-\delta_{\ell,h})\, Z_{\ell,h}(X_\ell)\, W_{\ell,h}^{O},
\label{eq:gated_attention}
\end{equation}
where $Z_{\ell,h}(X_\ell)$ is the output of head $h$, $W_{\ell,h}^{O}$ is its block of the output projection, and $b_\ell^{O}$ is the shared output bias. Stacking all indicators gives $\delta \in \{0,1\}^{M}$ with entries $\delta_i$, where $\delta = \mathbf{0}$ recovers the dense model. Given a nonempty task set $\mathcal{T} \subseteq \{\text{pose}, \text{depth}, \text{point}\}$ and a head retention ratio $\rho \in [0,1]$, we remove $K$ heads across all layers:
\begin{equation}
\sum_{i=1}^{M} \delta_i = K, \qquad K = \lfloor (1-\rho) M \rfloor.
\label{eq:head_budget}
\end{equation}
Among all subnetworks of this size, we seek the one that best preserves the dense model's predictions for $\mathcal{T}$ on unlabeled calibration scenes.

\section{Reliable Modeling of Head Interactions}
\label{sec:head_interactions}

% Pruning heads for a requested task set requires assessing how well a set of retained heads preserves the requested geometric outputs. As discussed in the introduction, scoring heads independently overlooks their interactions, while estimating these interactions from limited calibration data can be unreliable. Fig.~\ref{fig:overview} gives an overview of \method. Stage 1 builds a task-specific predictor of subnetwork fidelity in four steps and uses it to select heads, and Stage 2 extracts the selected subnetwork. \textbf{Step \ding{172}} uses dense-model predictions as label-free targets to define a fidelity loss for each task. \textbf{Step \ding{173}} approximates this loss with a local quadratic model that captures both individual head sensitivities and pairwise interactions. \textbf{Step \ding{174}} estimates this model efficiently through random projections of output residuals. \textbf{Step \ding{175}} shrinks the interaction terms toward zero to limit the influence of estimation noise. The resulting predictor guides subnetwork selection under the prescribed head budget.

\begin{figure*}
    \centering
    \includegraphics[width=\linewidth]{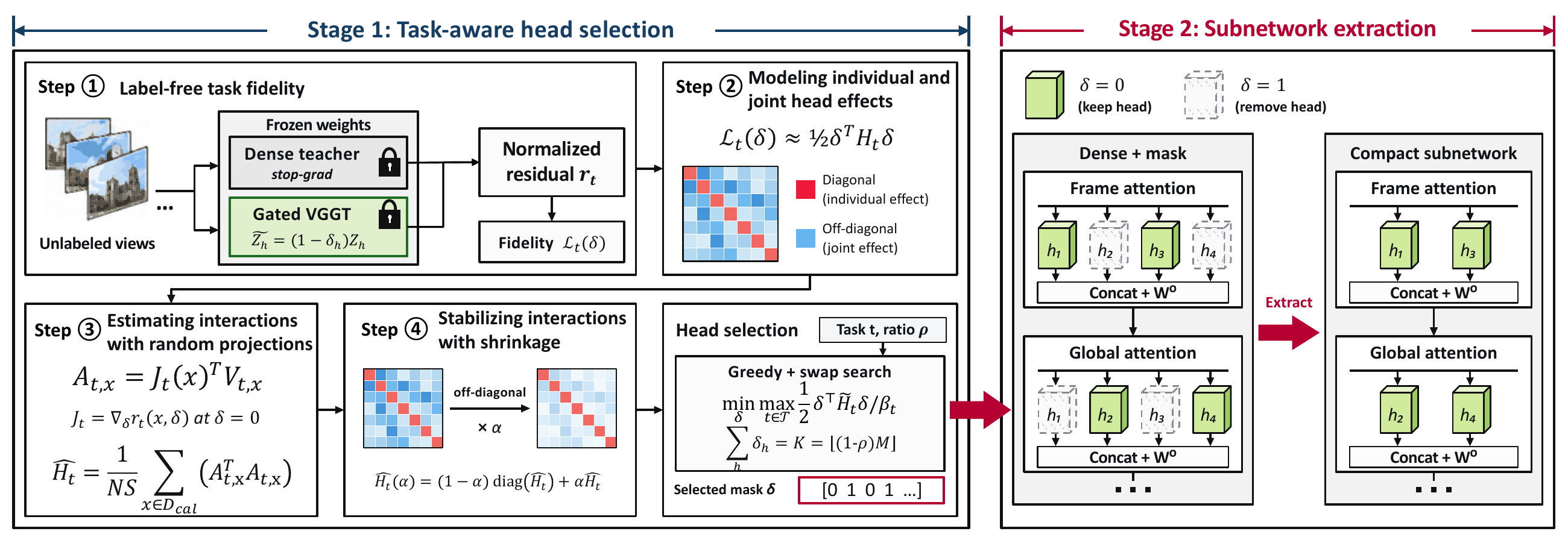}
    \caption{Overview of \method. Stage 1 selects heads in four steps. Dense-model predictions on unlabeled views define a label-free task fidelity (Step \ding{172}), a quadratic model captures individual and joint head effects (Step \ding{173}), random projections estimate the interactions (Step \ding{174}), and shrinkage stabilizes them (Step \ding{175}) before greedy and swap search under the head budget. Stage 2 extracts the compact subnetwork by removing the masked heads ($\delta_h = 1$) from frame and global attention.}
    
    \label{fig:overview}
    \vspace{-15pt}
\end{figure*}

Pruning heads for a requested task set requires assessing how well a set of retained heads preserves the requested geometric outputs. As discussed in the introduction, this assessment faces two challenges: scoring heads independently overlooks their interactions, while estimating these interactions from limited calibration data can be unreliable. As shown in Fig.~\ref{fig:overview}, \method{} works in two stages. Stage 1 addresses both challenges by building a task-specific predictor of subnetwork fidelity in four steps and then using it to select heads. In this stage, \textbf{Step \ding{172}} defines a fidelity loss for each task, using dense-model predictions as label-free targets. To account for head interactions, \textbf{Step \ding{173}} approximates this loss with a local quadratic model that captures both individual head sensitivities and pairwise interactions. \textbf{Step \ding{174}} then estimates this model efficiently through random projections of output residuals. Finally, \textbf{Step \ding{175}} shrinks the interaction terms toward zero, which limits the influence of estimation noise from the small calibration set. The resulting predictor guides head selection under the prescribed head budget, which completes Stage 1. Stage 2 then extracts the selected heads into a compact subnetwork, as described in Section~\ref{sec:circuit_selection}.

\textbf{Step \ding{172}: Label-free task fidelity.}
Subnetwork selection requires measuring how well a candidate preserves the requested geometric outputs without ground-truth labels. We use the dense model's predictions as fixed targets and compare each subnetwork against them on the same input scenes. Let $F_t(x;\delta)$ denote the prediction for task $t$ on scene $x$, and let $y_t^0(x)=F_t(x;\mathbf{0})$ be the dense prediction with all heads retained. A task-specific transform $\psi_t$ converts each prediction into a vector of geometric quantities for comparison. For pose, it collects relative rotations, relative translations, and focal lengths. For depth, it uses log-depth values. For point maps, it uses the corresponding 3D points in a shared coordinate system. The task residual is the difference between the transformed predictions of the subnetwork and the dense model:
\begin{equation}
    r_t(x,\delta)
    =\psi_t(F_t(x;\delta))-\psi_t(y_t^0(x)).
    \label{eq:task_residual}
\end{equation}
The fidelity loss is half the mean squared residual norm over the $N$ unlabeled calibration scenes in $\mathcal{D}_{\mathrm{cal}}$:
\begin{equation}
    \mathcal{L}_t(\delta)
    =\frac{1}{2N}\sum_{x\in\mathcal{D}_{\mathrm{cal}}}
      \|r_t(x,\delta)\|_2^2.
    \label{eq:task_fidelity}
\end{equation}
To make residuals comparable across scenes and tasks, translations and 3D points are normalized by the scene scale of the dense prediction, each residual block is normalized by its number of coordinates, and depth and point residuals are weighted by the dense-model confidence. All scales, confidence weights, and validity masks are fixed from the dense prediction, so every subnetwork is assessed against the same reference. When all heads are retained, the subnetwork matches the dense model, making the residual and loss zero. This is the starting point for the local approximation in Step \ding{173}. Calibration and selection use frozen weights and evaluation mode.
% When all heads are retained, the subnetwork matches the dense model, making the residual and loss zero. This provides the starting point for the local approximation in Step \ding{173}. Calibration and selection use frozen weights and evaluation mode.

\takeaway{The fidelity loss uses the dense model's own predictions as targets and keeps all weights frozen. It measures how far a pruned model drifts from the dense model on the outputs that the application requests.}

\textbf{Step \ding{173}: Modeling individual and joint head effects.}
Subnetwork selection needs to compare many head subsets, but evaluating each one with a full network pass is impractical. We therefore approximate the fidelity loss with a quadratic predictor that describes both the effect of removing each head alone and the effect of removing two heads together.

To build this predictor, we temporarily treat each binary removal indicator $\delta_i$ as a real-valued variable in Eq.~\ref{eq:gated_attention}. A head's contribution is multiplied by $1-\delta_i$, so an intermediate value such as $\delta_i=0.5$ halves that contribution. This relaxation lets us differentiate the task residual with respect to the gates at \(\delta=\mathbf{0}\), where all heads are retained. Let $J_t(x)$ denote the resulting residual Jacobian, whose $i$th column measures how the requested outputs respond to a small change in $\delta_i$. Averaging the inner products between these columns over the calibration scenes gives a matrix $H_t\in\mathbb{R}^{M\times M}$ over the $M$ heads:
\begin{equation}
    J_t(x)
    = \left.\frac{\partial r_t(x,\delta)}{\partial\delta}
      \right|_{\delta=\mathbf{0}},
    \qquad
    H_t = \frac{1}{N}\sum_{x\in\mathcal{D}_{\mathrm{cal}}}
      J_t(x)^\top J_t(x).
    \label{eq:gate_curvature}
\end{equation}
At the dense model, both the fidelity loss and its first derivative are zero because the predictions match the reference exactly. The second-order Taylor approximation of the loss therefore contains only the quadratic term:
\begin{equation}
    \mathcal{L}_t(\delta)\approx q_t(\delta)=\frac{1}{2}\delta^\top H_t\delta.
    \label{eq:local_fidelity}
\end{equation}
The matrix $H_t$ is the gate-space generalized Gauss--Newton matrix~\cite{martens2020new}, and it equals the loss Hessian at this point because the residual is zero.

During subnetwork selection, each gate is restricted to \(0\) or \(1\), so each head is either fully retained or removed. Since $\delta_i^2=\delta_i$ for binary indicators, the predictor separates into individual removal costs and pairwise interactions:
\begin{equation}
    q_t(\delta)
    = \underbrace{\frac{1}{2}\sum_{i=1}^{M}H_{t,ii}\delta_i}
        _{\text{individual sensitivities}}
    + \underbrace{\sum_{i<j}H_{t,ij}\delta_i\delta_j}
        _{\text{pairwise interactions}}.
    \label{eq:pairwise_fidelity}
\end{equation}
The diagonal entry \(H_{t,ii}\) measures the local sensitivity of head \(i\). An off-diagonal entry \(H_{t,ij}\) is the additional predicted fidelity loss from removing heads \(i\) and \(j\) together, relative to the sum of their separate predicted losses. A positive entry indicates reinforcing residual changes while a negative entry indicates partial cancellation. Since the loss is measured at the final task output, these terms can connect heads in different layers and in frame and global attention.

\takeaway{One matrix $H_t$ per task predicts the fidelity loss of any head subset. Its diagonal gives the cost of removing each head alone, and its off-diagonal entries correct this cost when heads are removed together.}

\textbf{Step \ding{174}: Estimating interactions with random projections.}
Estimating $H_t$ requires knowing how each head affects the task residual vector $r_t(x,\delta)$. Because this vector contains many geometric coordinates, explicitly constructing its Jacobian with respect to all head gates is expensive. We instead project the residual vector onto random directions and differentiate each resulting scalar, which gives the sensitivities of all heads along that direction. For every scene and task, we draw independent probe vectors $v_{t,x,s}$, $s = 1,\dots,S$, with the same dimension as the residual vector, whose entries are independently $+1$ or $-1$ with equal probability. The gradient of a projected residual with respect to the removal indicators at the dense model is
\begin{equation}
    a_{t,x,s}
    = \left.\nabla_\delta
      \big[v_{t,x,s}^{\top}r_t(x,\delta)\big]
      \right|_{\delta=\mathbf{0}}
    = J_t(x)^\top v_{t,x,s}.
    \label{eq:projected_residual_gradient}
\end{equation}
Averaging the outer products of these gradients over scenes and probes gives the interaction estimate:
\begin{equation}
    \widehat H_t
    = \frac{1}{NS}\sum_{x\in\mathcal{D}_{\mathrm{cal}}}
      \sum_{s=1}^{S}a_{t,x,s}a_{t,x,s}^{\top}.
    \label{eq:interaction_estimate}
\end{equation}
This estimate has two useful properties. First, the probes satisfy $\mathbb{E}[v_{t,x,s}v_{t,x,s}^{\top}]=I$, so $\widehat H_t$ equals $H_t$ in expectation regardless of the number of probes and recovers both individual head sensitivities and pairwise interactions. Second, $\widehat H_t$ is an average of outer products and is therefore positive semidefinite, so the resulting quadratic predictor never predicts a negative fidelity loss.

Each differentiation returns an $M$-dimensional vector containing all head sensitivities to one projected residual, so the interaction matrix is estimated without storing the full residual Jacobian. We differentiate the projected residual because its gate derivatives can be nonzero at the dense model, whereas the gradient of the squared fidelity loss vanishes there. Because the calibration set is small, individual interaction estimates can still be noisy, motivating the shrinkage in Step \ding{175}.

\takeaway{Random projections estimate $H_t$ without forming the full residual Jacobian. Each projection returns the sensitivities of all heads at once, and the estimate equals $H_t$ in expectation.}

\textbf{Step \ding{175}: Stabilizing interactions with shrinkage.}
Noise in the estimated interactions can mislead subnetwork selection. To limit its influence, we shrink the interaction terms toward zero while preserving individual head sensitivities. Let $\alpha\in[0,1]$ denote the weight on the estimated interactions and let $\operatorname{Diag}$ keep only a matrix's diagonal entries. The stabilized estimate is
\begin{equation}
    \widetilde H_t
    = (1-\alpha)\operatorname{Diag}(\widehat H_t)
      + \alpha\widehat H_t.
    \label{eq:interaction_shrinkage}
\end{equation}
This leaves individual sensitivities unchanged and multiplies every pairwise interaction by $\alpha$, so smaller values impose stronger shrinkage. At $\alpha=0$, the predictor uses only individual sensitivities. At $\alpha=1$, it uses the full estimated interactions. The matrix $\widetilde H_t$ remains positive semidefinite for every $\alpha$ in this range. Replacing $H_t$ in Eq.~\ref{eq:local_fidelity} with $\widetilde H_t$ gives the stabilized predictor $\widetilde q_t$, which for binary indicators reads
\begin{equation}
    \widetilde q_t(\delta)
    = \frac{1}{2}\sum_{i=1}^{M}\widehat H_{t,ii}\delta_i
    + \alpha\sum_{i<j}\widehat H_{t,ij}\delta_i\delta_j.
    \label{eq:shrunk_predictor}
\end{equation}
Compared with Eq.~\ref{eq:pairwise_fidelity}, the only change is the factor $\alpha$ on the interaction term.

\takeaway{A single weight $\alpha$ scales all pairwise interactions and keeps the individual sensitivities intact. The stabilized predictor $\widetilde q_t$ is the score used to select subnetworks.}

\begin{figure*}
    \centering
    \includegraphics[width=.9\linewidth]{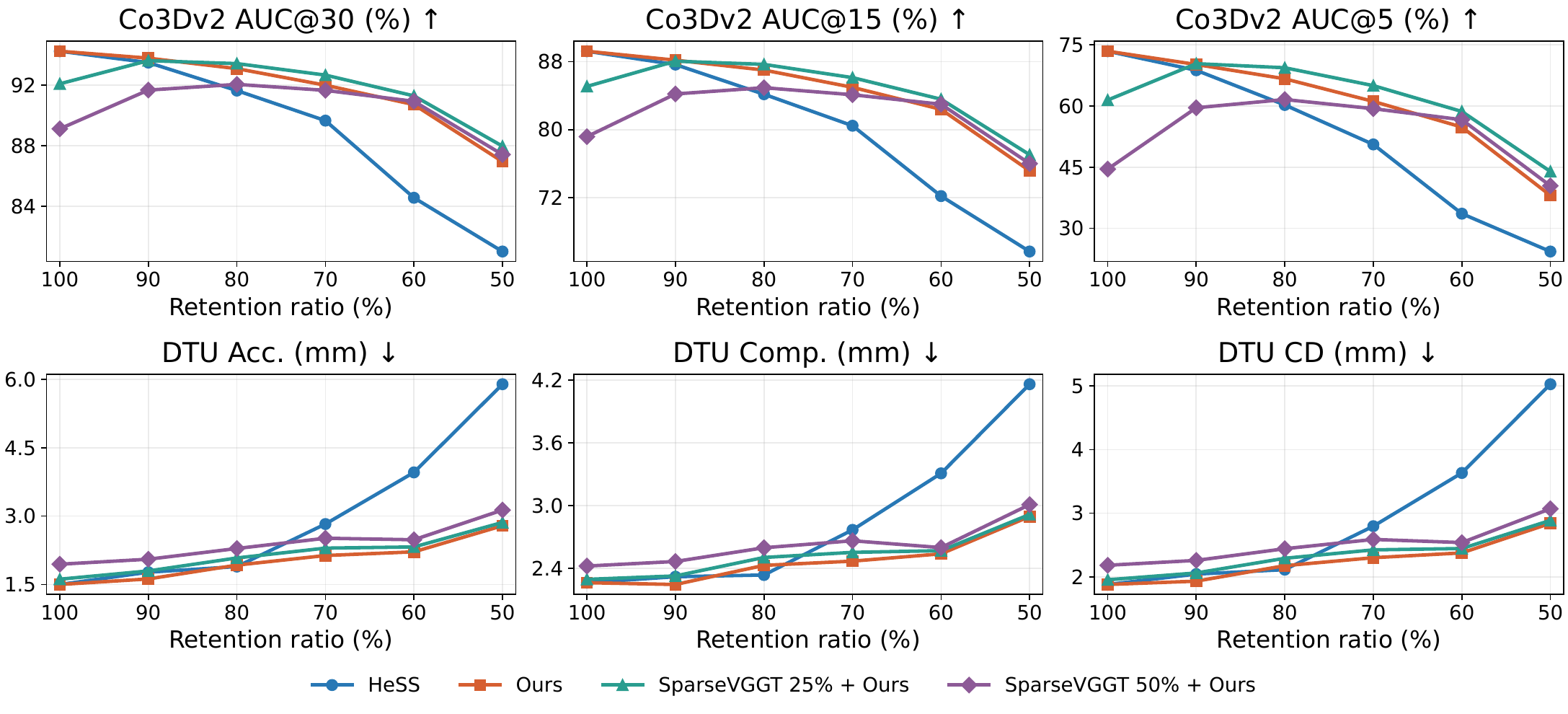}
    \caption{Comparison of \method, HeSS, SparseVGGT, SparseVGGT+\method across retention ratios on Co3Dv2 and DTU. Higher AUC and lower Acc, Comp, and CD indicate better performance.}
    \vspace{-15pt}
    \label{fig:co3d_dtu}
\end{figure*}

\section{Task-Aware Subnetwork Extraction}
\label{sec:circuit_selection}

The stabilized fidelity predictors provide the costs for selecting a head subnetwork at the requested head retention ratio, which corresponds to the head selection block in Fig.~\ref{fig:overview}. Selection combines the task losses into a normalized objective and uses greedy head removal followed by swaps to refine the subnetwork. Validation against the dense model determines the interaction weight $\alpha$, after which we pack the selected subnetwork for execution.

\textbf{Balancing fidelity across requested tasks.}
A joint subnetwork should preserve all requested outputs, but pose, depth, and point-map losses measure different quantities. Combining these losses requires normalization so that their scales do not dominate selection. We specify a positive reference loss $\beta_t$ for each task and express its predicted fidelity loss relative to this scale. The reference losses are fixed before selection and shared across candidate subnetworks. We define $\Phi_{\mathcal{T}}$ as the largest normalized predicted loss across the requested tasks $\mathcal{T}$ and minimize it subject to the head budget in Eq.~\ref{eq:head_budget}:
\begin{equation}
    \Phi_{\mathcal{T}}(\delta)
    =\max_{t\in\mathcal{T}}\frac{\widetilde q_t(\delta)}{\beta_t},
    \qquad
    \min_{\delta}
       \Phi_{\mathcal{T}}(\delta).
    \label{eq:circuit_objective}
\end{equation}
For one task, this reduces to minimizing its predicted fidelity loss. For multiple tasks, it minimizes the largest normalized loss, preventing a small loss on one task from compensating for a large relative loss on another.

\textbf{Selecting heads with greedy search.}
Finding the best subnetwork by exhaustive search is impractical because of the number of possible head subsets. We instead start from the dense model and remove one head at a time until $M-K=\lceil\rho M\rceil$ heads remain. Each choice accounts for the heads already removed through the joint fidelity objective. Let $e_i$ be the vector with a $1$ at position $i$ and zeros elsewhere, so $\delta+e_i$ additionally removes a currently retained head $i$. The corresponding change in task $t$'s predicted loss, denoted by $m_{t,i}(\delta)$, is
\begin{equation}
    m_{t,i}(\delta)
    =\widetilde q_t(\delta+e_i)-\widetilde q_t(\delta)
    =(\widetilde H_t\delta)_i+\frac{1}{2}\widetilde H_{t,ii}.
    \label{eq:greedy_marginal}
\end{equation}
At each step, we remove the head that minimizes the updated joint objective $\Phi_{\mathcal{T}}(\delta+e_i)$. For a single task, this is the head with the smallest $m_{t,i}(\delta)$. For multiple tasks, we compare the updated normalized losses across all requested tasks, since the task with the largest loss can change after a removal. The vector $\widetilde H_t\delta$ is updated by adding column $i$ of $\widetilde H_t$, so each greedy step costs time linear in the number of heads. After greedy removal, a swap refinement exchanges a removed head with a retained head whenever the exchange lowers $\Phi_{\mathcal{T}}$, which keeps the head budget unchanged.

\textbf{Choosing the interaction weight by validation.}
The interaction weight $\alpha$ determines how much the estimated interactions influence the selected subnetwork. We choose it by comparing the actual outputs of the resulting subnetworks against the dense model on a separate unlabeled validation set. For each $\alpha\in\{0,0.25,0.5,0.75,1\}$, we construct the task matrices and run the same search at the requested head retention ratio. Let $\mathcal{L}^{\mathrm{val}}_t$ denote Eq.~\ref{eq:task_fidelity} evaluated on the validation set. Each candidate subnetwork receives the validation score $\max_{t\in\mathcal{T}}\mathcal{L}^{\mathrm{val}}_t(\delta)/\beta_t$, where a smaller score indicates higher fidelity. The task scales remain fixed across all candidates, and validation uses only dense-model predictions and frozen weights. As shown in Tab.~\ref{tab:alpha_sensitivity}, we use a single shared value that minimizes the geometric mean of this score over all retention ratios, which gives $\alpha=0.5$. The same stabilized matrices therefore serve every head budget.

\section{Evaluation}
\subsection{Experimental Setup}

\textbf{Settings.} We evaluate \method on the open-source VGGT-1.2B model~\cite{wang2025vggt}. The model contains $M=768$ attention heads across frame and global attention. Calibration uses 30 unlabeled RGB images from five 7-Scenes sequences~\cite{shotton2013scene}, organized into five six-view inputs ($N = 5$) with $S = 24$ probes per input and task. The frozen dense model provides the supervision, and all pretrained weights remain unchanged. We set the interaction weight to $\alpha=0.5$, selected on 12 validation images from two other 7-Scenes sequences, and specify the subnetwork size by the head retention ratio $\rho$. To test generalization, we also apply \method to the $\pi^3$ model~\cite{wang2025pi}.

\textbf{Baselines.} We compare against HeSS~\cite{kim2026hess}, which assigns different token-level sparsity ratios to attention heads according to their sensitivity. Both methods are applied to all frame and global attention heads. To evaluate compatibility with block-sparse attention, we also apply \method to SparseVGGT~\cite{wang2026block}, fixing its attention-block pruning ratio at 25\% or 50\%. For these hybrids, $\rho$ specifies the percentage of heads retained, independently of the fixed block sparsity.

\textbf{Datasets and metrics.} We evaluate camera pose estimation on Co3Dv2~\cite{reizenstein2021common} and point-map reconstruction on DTU~\cite{jensen2014large}. Depth estimation is evaluated on KITTI~\cite{geiger2013vision}, an outdoor driving benchmark with LiDAR-based ground-truth depth. Following VGGT~\cite{wang2025vggt}, the pose error of each image pair is the maximum of its relative rotation and translation angular errors, and we report the area under the cumulative error curve (AUC) up to each threshold. For point maps, we report Accuracy (Acc), Completeness (Comp), and Chamfer Distance (CD). Accuracy is the mean distance from predicted points to their nearest ground-truth points, Completeness measures the reverse direction, and Chamfer Distance is their mean. For depth, we report the absolute relative error (Abs Rel), the root mean squared error (RMSE), and the threshold accuracy $\delta_1$, which is the percentage of pixels whose predicted depth is within a factor of 1.25 of the ground truth. Higher AUC and $\delta_1$ and lower Acc, Comp, CD, Abs Rel, and RMSE indicate better performance.

% temporary: marks numbers that must be recomputed from the raw data
\newcommand{\chk}[1]{\textcolor{red}{#1}}

\subsection{Performance vs retention ratio}
\textbf{Accuracy across retention ratios.} Figure~\ref{fig:co3d_dtu} compares \method, HeSS, and SparseVGGT+\method{} as retention decreases from 100\% to 50\%, with SparseVGGT block pruning fixed at 25\% or 50\%. For every \method curve, we extract one subnetwork per retention ratio with the multi-task objective of Section~\ref{sec:circuit_selection}, and we evaluate this same subnetwork on both Co3Dv2 and DTU. At 50\% retention, \method exceeds HeSS by 5.93 percentage points in AUC@30 on Co3Dv2. On DTU, it reduces Chamfer distance by 43.5\% relative to HeSS at the same operating point. Combining \method with SparseVGGT further improves pose performance: SparseVGGT+\method with 25\% block pruning gains 1.02 AUC@30 points over standalone \method at this head budget. At both block pruning levels, SparseVGGT+\method maintains lower reconstruction errors than HeSS, although its errors are higher than those of standalone \method. These results demonstrate that a single multi-task subnetwork remains effective alongside block-sparse attention.

\begin{figure}
    \centering
    \includegraphics[width=\linewidth]{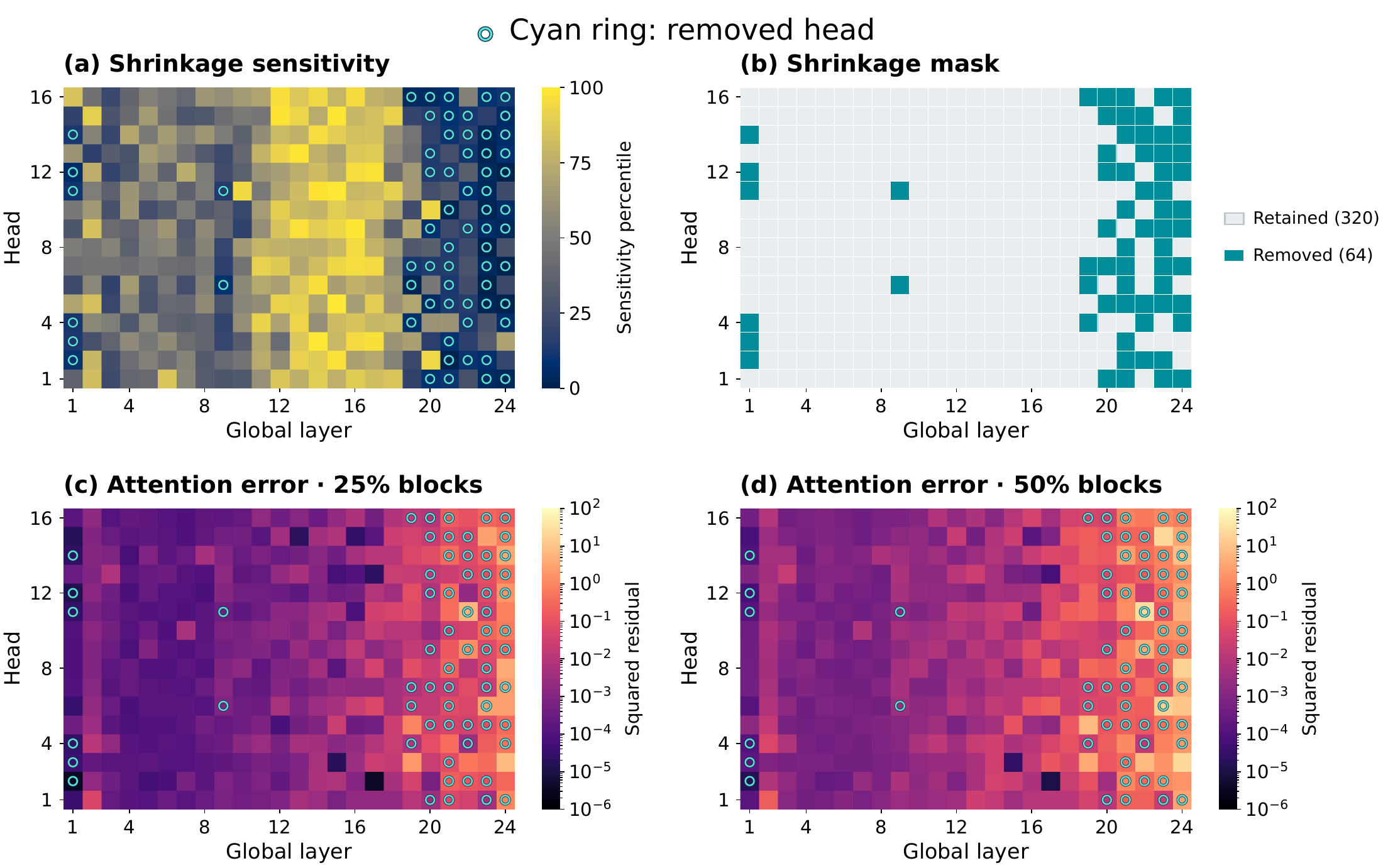}
    \caption{Head selection versus block-sparse attention errors over 24 global-attention layers with 16 heads each. (a) Sensitivity percentiles. (b) Selection mask with 64 of 384 heads removed. (c, d) Squared attention residuals under 25\% and 50\% block pruning. Cyan rings mark removed heads.}
    \label{fig:head}
    \vspace{-15pt}
\end{figure}

\textbf{Why head pruning improves SparseVGGT.} Fig.~\ref{fig:head} explains this gain using the global-attention heads at 90\% retention. Fig.~\ref{fig:head}(a) shows that the heads with the lowest task sensitivity cluster in the last six global layers, and Fig.~\ref{fig:head}(b) shows that 56 of the 64 removed global heads lie there. Fig.~\ref{fig:head}(c) and (d) plot the squared residual between the block-sparse and dense outputs of each head under 25\% and 50\% block pruning. This error concentrates in the same six layers, which hold about 98\% of the total. The removed heads, marked by cyan rings, make up 16.7\% of the global heads but carry 51\% and 46\% of the total error. Removing them therefore discards heads that matter little to the target tasks yet propagate block-pruning errors, which improves pose accuracy over SparseVGGT alone.

\begin{figure}
    \centering
    \includegraphics[width=\linewidth]{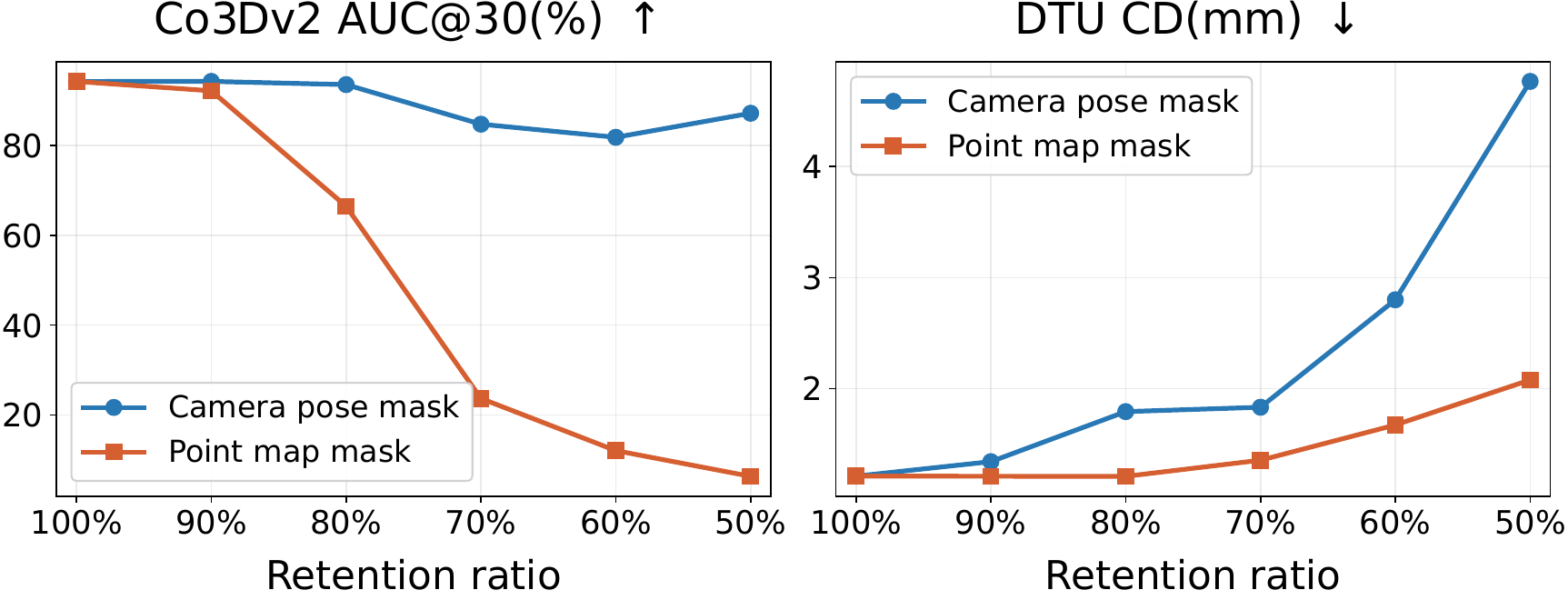}
    \caption{Pose-conditioned and point-map-conditioned subnetworks evaluated on Co3Dv2 and DTU at matched head retention ratios.}
    \label{fig:task}
    \vspace{-10pt}
\end{figure}

\subsection{Task-conditioned evaluation}

\begin{table}[t]
\centering
\caption{Depth estimation on KITTI at 50\% retention. Our subnetwork is conditioned on the depth task and retains 50\% of the heads, while HeSS retains 50\% of the attention blocks.}
\label{tab:kitti_depth}
\footnotesize
\begin{tabular}{lcccc}
\toprule
Method & Retention & Abs Rel $\downarrow$ & RMSE $\downarrow$ & $\delta_1$ (\%) $\uparrow$ \\
\midrule
VGGT (dense) & 100\% & 0.05181 & 3.299 & 96.82 \\
\midrule
HeSS & 50\% & 0.13359 & 4.356 & 82.96 \\
\rowcolor{gray!20}
Ours & 50\% & \textbf{0.06774} & \textbf{3.823} & \textbf{94.53} \\
\bottomrule
\end{tabular}
\vspace{-15pt}
\end{table}

To assess whether task-specific selection benefits the corresponding task, we compare pose-conditioned and point-map-conditioned masks at matched head retention ratios on both benchmarks, as shown in Figure~\ref{fig:task}.
On Co3Dv2, the pose-conditioned mask achieves 93.52 AUC@30 at 80\% retention, compared with 66.43 for the point-map-conditioned mask. The advantage widens at 50\% retention, where the two masks achieve 87.15 and 6.32, respectively. On DTU, the point-map-conditioned mask yields a lower CD of 1.21\,mm at 80\% retention and 2.08\,mm at 50\%, compared with 1.79\,mm and 4.77\,mm for the pose-conditioned mask. These results support task-conditioned subnetwork extraction: matching the selection objective to the evaluated task yields better performance, with larger gains at 50\% retention. 

We further extract a depth-conditioned subnetwork and evaluate it on KITTI, as shown in Table~\ref{tab:kitti_depth}. With half of the heads, the depth-conditioned subnetwork stays close to the dense model and keeps $\delta_1$ within 2.3 percentage points of dense VGGT. Moreover, it reduces Abs Rel by 49.3\% and improves $\delta_1$ by 11.57 percentage points relative to HeSS at the same retention ratio.

\begin{table}[t]
    \centering
    \caption{Sensitivity to interaction weight $\alpha$. Mean denotes the unweighted average over the five sparse retention ratios (90\%--50\%), excluding the dense model (100\%).}
    \label{tab:alpha_sensitivity}
    \footnotesize
    \setlength{\tabcolsep}{5pt}
    \begin{tabular}{@{}lccccc@{}}
        \toprule
        Retention & $\alpha=0$ & $0.25$ & $0.5$ & $0.75$ & $1$ \\
        \midrule
        \multicolumn{6}{l}{Validation score ($\times 10^{-3}$) $\downarrow$} \\
        Geo.\ mean & 7.660 & 6.004 & \textbf{5.566} & 6.530 & 8.490 \\
        \midrule
        \multicolumn{6}{@{}l}{\textit{Co3Dv2 AUC@30 (\%) $\uparrow$}} \\
        100\% & \multicolumn{5}{c}{94.22} \\
        90\%  & 93.94 & 93.88 & 93.77 & 94.02 & 93.65 \\
        80\%  & 89.71 & 92.82 & 93.07 & 93.10 & 93.04 \\
        70\%  & 87.26 & 92.13 & 91.98 & 92.59 & 92.19 \\
        60\%  & 87.68 & 91.51 & 90.70 & 88.76 & 88.67 \\
        50\%  & 85.78 & 83.60 & 86.94 & 86.00 & 85.22 \\
        \rowcolor{gray!20}
        Mean  & 88.88 & 90.79 & \textbf{91.29} & 90.89 & 90.55 \\
        \midrule
        \multicolumn{6}{@{}l}{\textit{DTU Acc (mm) $\downarrow$}} \\
        100\% & \multicolumn{5}{c}{0.918} \\
        90\%  & 0.925 & 0.925 & 0.921 & 0.918 & 0.918 \\
        80\%  & 0.919 & 0.934 & 0.928 & 0.915 & 0.917 \\
        70\%  & 0.948 & 0.947 & 0.958 & 0.951 & 0.931 \\
        60\%  & 1.024 & 0.948 & 0.952 & 0.981 & 0.980 \\
        50\%  & 1.077 & 1.095 & 1.083 & 1.086 & 1.115 \\
        \rowcolor{gray!20}
        Mean  & 0.979 & 0.970 & \textbf{0.968} & 0.970 & 0.972 \\
        \bottomrule
    \end{tabular}
    \vspace{-10pt}
\end{table}

\subsection{Sensitivity study}
We vary the interaction weight $\alpha\in\{0,0.25,0.5,0.75,1\}$ across head retention ratios from 90\% to 50\%. Recall that $\alpha=0$ uses only individual head sensitivities, while $\alpha=1$ includes all estimated interactions without shrinkage. As shown in Table~\ref{tab:alpha_sensitivity}, no single value performs best at every retention ratio. Nevertheless, $\alpha=0.5$ achieves both the highest mean AUC@30 on Co3Dv2 (91.29\%) and the lowest mean Acc on DTU (0.968\,mm), with each mean computed over the five sparse settings. It also performs best on both metrics at 50\% retention, the smallest subnetwork budget evaluated. Under Eq.~\ref{eq:interaction_shrinkage}, this setting halves the estimated off-diagonal interactions while preserving individual head sensitivities. Together, these results support the existing choice of $\alpha=0.5$ as a shared default across tasks and subnetwork sizes.

\begin{figure}
    \centering
    \includegraphics[width=\linewidth]{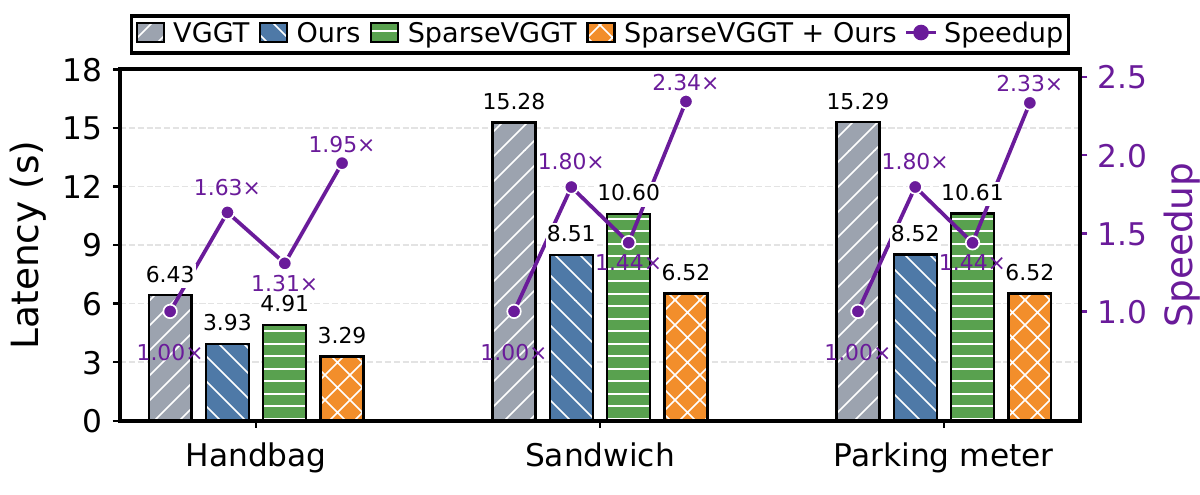}
    \vspace{-10pt}
    \caption{End-to-end latency and speedup relative to VGGT.}
    \label{fig:e2e}
    \vspace{-15pt}
\end{figure}

\subsection{Efficiency analysis}
We evaluate end-to-end inference latency on three Co3Dv2 sequences (handbag, sandwich, and parking meter), using 100 distinct frames per sequence and a single NVIDIA A100 40GB GPU per run. 
We time the complete forward pass, including all prediction heads, excluding model loading, preprocessing, and downstream reconstruction. Our method uses 50\% head retention, and SparseVGGT uses 50\% block sparsity. As shown in Figure~\ref{fig:e2e}, physically removing the pruned heads achieves \(1.63\times\) to \(1.80\times\) speedup over VGGT, compared with \(1.31\times\) to \(1.44\times\) for SparseVGGT. Combining our method with SparseVGGT increases the speedup to \(1.95\times\) to \(2.34\times\) over VGGT, providing an additional \(1.49\times\) to \(1.63\times\) acceleration over SparseVGGT alone. 

\begin{table}[t]
    \centering
    \caption{Generalization to another feed-forward 3D reconstruction model: results on $\pi^3$ at 50\% head retention. }
    \label{tab:pi3}
    \footnotesize
    \setlength{\tabcolsep}{4pt}
    \begin{tabular}{@{}lcccccc@{}}
        \toprule
        & \multicolumn{3}{c}{Co3Dv2 AUC (\%) $\uparrow$}
        & \multicolumn{3}{c}{DTU (mm) $\downarrow$} \\
        \cmidrule(lr){2-4} \cmidrule(l){5-7}
        Method & @30 & @15 & @5 & Acc & Comp & CD \\
        \midrule
        HeSS    & 78.63 & 61.76 & 20.11 & 3.767 & 4.063 & 3.915 \\
        \rowcolor{gray!20}
        \method & \textbf{83.54} & \textbf{68.21} & \textbf{29.71} & \textbf{2.609} & \textbf{3.006} & \textbf{2.807} \\
        \bottomrule
    \end{tabular}
    \vspace{-15pt}
\end{table}

\subsection{Generalization to other models}
To show that \method generalizes beyond VGGT to other feed-forward 3D reconstruction models, we apply it to $\pi^3$~\cite{wang2025pi} and compare it with HeSS at 50\% head retention. As shown in Table~\ref{tab:pi3}, \method performs better on all six metrics. On Co3Dv2, it improves AUC@30, AUC@15, and AUC@5 by 4.91, 6.45, and 9.60 percentage points, respectively. On DTU, accuracy and completeness errors decrease by 30.7\% and 26.0\%, and Chamfer distance falls from 3.92 to 2.81 mm, a 28.3\% reduction. These results confirm that \method transfers to another feed-forward 3D reconstruction model and preserves its geometric predictions at high sparsity.

\section{Related Work}
Recent work accelerates feed-forward 3D reconstruction through quantization, token reduction, and sparse attention. QuantVGGT~\cite{feng2026quantized} mitigates activation outliers and stabilizes calibration, while FGQ~\cite{zhang2026not} incorporates task-dependent sensitivity into quantization. FastVGGT~\cite{shen2026fastvggt} merges redundant tokens for global attention, and Spark3R~\cite{tang2026spark3r} combines query-token merging with key--value token pruning. SparseVGGT~\cite{wang2026block} introduces block-sparse global attention, while AVGGT~\cite{sun2026avggt} converts early global layers to frame attention and subsamples keys and values. HeSS~\cite{kim2026hess} further uses curvature-based sensitivity to geometric errors to redistribute attention-block budgets among global-attention heads. Our focus is task-conditioned subnetwork extraction: identifying subsets of complete heads across frame and global attention that jointly preserve requested geometric outputs. Whereas HeSS allocates sparsity within heads, \method models cross-head interactions using label-free dense-model targets to select a fixed subnet for each task set and head budget, yielding compact executable subnetworks without updating pretrained weights.

\section{Conclusion}
\label{sec:conclusion}
We presented \method, a training-free framework for extracting compact, task-aware head subnetworks from a frozen visual geometry transformer. Treating the pretrained model as a parent network, \method selects complete heads across frame and global attention using dense-model predictions as label-free targets. Task-aware gate-space Gauss-Newton matrices model joint head effects, while shrinkage limits the influence of estimation noise. A normalized multi-task objective guides selection at a prescribed head retention ratio, yielding structurally executable subnetworks for different tasks without fine-tuning. Experiments on camera pose estimation and point-map reconstruction show that the extracted subnetworks better preserve task performance than HeSS at reduced retention ratios, supporting task-aware structured head pruning as a way to specialize a unified geometry model.

\AtNextBibliography{\small}
\printbibliography{}

@article{kwon2022fast,  
title={A fast post-training pruning framework for transformers},  
author={Kwon, Woosuk and Kim, Sehoon and Mahoney, Michael W and Hassoun, Joseph and Keutzer, Kurt and Gholami, Amir},  
journal={Advances in Neural Information Processing Systems},  
volume={35},  
pages={24101--24116},  
year={2022}
}

@article{ledoit2004well,  
title={A well-conditioned estimator for large-dimensional covariance matrices},  
author={Ledoit, Olivier and Wolf, Michael},  
journal={Journal of multivariate analysis},  
volume={88},  
number={2},  
pages={365--411},  
year={2004},  
publisher={Elsevier}
}

@inproceedings{wang2025vggt,
  title = {{VGGT}: Visual Geometry Grounded Transformer},
  author = {Wang, Jianyuan and Chen, Minghao and Karaev, Nikita and Vedaldi, Andrea and Rupprecht, Christian and Novotny, David},
  booktitle = {Proceedings of the IEEE/CVF Conference on Computer Vision and Pattern Recognition},
  year = {2025}
}

@inproceedings{wang2026block,
  title={Block-sparse global attention for efficient multi-view geometry transformers},
  author={Wang, Chung-Shien Brian and Schmidt, Christian and Piekenbrinck, Jens and Leibe, Bastian},
  booktitle={Proceedings of the IEEE/CVF Conference on Computer Vision and Pattern Recognition},
  pages={14546--14555},
  year={2026}
}

@inproceedings{sun2026avggt,
  title={Avggt: Rethinking global attention for accelerating vggt},
  author={Sun, Xianbing and Zhu, Zhikai and Lou, Zhengyu and Yang, Bo and Tang, Jinyang and Zhang, Liqing and Wang, He and Zhang, Jianfu},
  booktitle={Proceedings of the IEEE/CVF Conference on Computer Vision and Pattern Recognition},
  pages={251--260},
  year={2026}
}

@article{kim2026hess,
  title={HeSS: Head sensitivity score for sparsity redistribution in VGGT},
  author={Kim, Yongsung and Song, Wooseok and Lew, Jaihyun and Hwangbo, Hun and Lee, Jaehoon and Yoon, Sungroh},
  journal={arXiv preprint arXiv:2603.25336},
  year={2026}
}

@article{elhage2021mathematical,
  title={A mathematical framework for transformer circuits},
  author={Elhage, Nelson and Nanda, Neel and Olsson, Catherine and Henighan, Tom and Joseph, Nicholas and Mann, Ben and Askell, Amanda and Bai, Yuntao and Chen, Anna and Conerly, Tom and others},
  journal={Transformer Circuits Thread},
  volume={1},
  number={1},
  pages={12},
  year={2021}
}

@article{conmy2023towards,
  title={Towards automated circuit discovery for mechanistic interpretability},
  author={Conmy, Arthur and Mavor-Parker, Augustine and Lynch, Aengus and Heimersheim, Stefan and Garriga-Alonso, Adri{\`a}},
  journal={Advances in Neural Information Processing Systems},
  volume={36},
  pages={16318--16352},
  year={2023}
}

@inproceedings{feng2026quantized,
  title={Quantized visual geometry grounded transformer},
  author={Feng, Weilun and Qin, Haotong and Wu, Mingqiang and Yang, Chuanguang and Li, Yuqi and Li, Xiangqi and An, Zhulin and Huang, Libo and Zhang, Yulun and Magno, Michele and others},
  booktitle={International Conference on Learning Representations},
  volume={2026},
  pages={59817--59838},
  year={2026}
}

@article{zhang2026not,
  title={Not All Tasks Quantize Equally: Fisher-Guided Quantization for Visual Geometry Transformer},
  author={Zhang, Yipu and Cheng, Jintao and Feng, Weilun and Luo, Jiehao and Yang, Chuanguang and An, Zhulin and Xu, Yongjun and Zhang, Wei},
  journal={arXiv preprint arXiv:2605.15828},
  year={2026}
}

@inproceedings{shen2026fastvggt,
  title={FastVGGT: Fast visual geometry transformer},
  author={Shen, You and Zhang, Zhipeng and Qu, Yansong and Zheng, Xiawu and Ji, Jiayi and Zhang, Shengchuan and Cao, Liujuan},
  booktitle={The Fourteenth International Conference on Learning Representations},
  year={2026}
}

@article{tang2026spark3r,
  title={Spark3R: Asymmetric Token Reduction Makes Fast Feed-Forward 3D Reconstruction},
  author={Tang, Zecheng and Fu, Jiaye and Gao, Qiankun and Li, Haijie and Wu, Yanmin and Zhang, Jiaqi and Ma, Siwei and Zhang, Jian},
  journal={arXiv preprint arXiv:2605.06270},
  year={2026}
}

@article{michel2019sixteen,
  title={Are sixteen heads really better than one?},
  author={Michel, Paul and Levy, Omer and Neubig, Graham},
  journal={Advances in neural information processing systems},
  volume={32},
  year={2019}
}

@inproceedings{voita2019analyzing,
  title={Analyzing multi-head self-attention: Specialized heads do the heavy lifting, the rest can be pruned},
  author={Voita, Elena and Talbot, David and Moiseev, Fedor and Sennrich, Rico and Titov, Ivan},
  booktitle={Proceedings of the 57th annual meeting of the association for computational linguistics},
  pages={5797--5808},
  year={2019}
}

@article{martens2020new,
  title={New insights and perspectives on the natural gradient method},
  author={Martens, James},
  journal={Journal of Machine Learning Research},
  volume={21},
  number={146},
  pages={1--76},
  year={2020}
}

@inproceedings{shotton2013scene,
  title={Scene coordinate regression forests for camera relocalization in RGB-D images},
  author={Shotton, Jamie and Glocker, Ben and Zach, Christopher and Izadi, Shahram and Criminisi, Antonio and Fitzgibbon, Andrew},
  booktitle={Proceedings of the IEEE conference on computer vision and pattern recognition},
  pages={2930--2937},
  year={2013}
}

@inproceedings{reizenstein2021common,
  title={Common objects in 3d: Large-scale learning and evaluation of real-life 3d category reconstruction},
  author={Reizenstein, Jeremy and Shapovalov, Roman and Henzler, Philipp and Sbordone, Luca and Labatut, Patrick and Novotny, David},
  booktitle={2021 IEEE/CVF International Conference on Computer Vision (ICCV)},
  pages={10881--10891},
  year={2021},
  organization={IEEE}
}

@inproceedings{jensen2014large,
  title={Large scale multi-view stereopsis evaluation},
  author={Jensen, Rasmus and Dahl, Anders and Vogiatzis, George and Tola, Engin and Aan{\ae}s, Henrik},
  booktitle={Proceedings of the IEEE conference on computer vision and pattern recognition},
  pages={406--413},
  year={2014}
}

@article{wang2025pi,
  title={$\pi^{3}$: Permutation-Equivariant Visual Geometry Learning},
  author={Wang, Yifan and Zhou, Jianjun and Zhu, Haoyi and Chang, Wenzheng and Zhou, Yang and Li, Zizun and Chen, Junyi and Pang, Jiangmiao and Shen, Chunhua and He, Tong},
  journal={arXiv preprint arXiv:2507.13347},
  year={2025}
}

@article{huang2026pointworld,
  title={Pointworld: Scaling 3d world models for in-the-wild robotic manipulation},
  author={Huang, Wenlong and Chao, Yu-Wei and Mousavian, Arsalan and Liu, Ming-Yu and Fox, Dieter and Mo, Kaichun and Fei-Fei, Li},
  journal={arXiv preprint arXiv:2601.03782},
  year={2026}
}

@article{wang2025depth,
  title={Depth anything with any prior},
  author={Wang, Zehan and Chen, Siyu and Yang, Lihe and Wang, Jialei and Zhang, Ziang and Zhao, Hengshuang and Zhao, Zhou},
  journal={arXiv preprint arXiv:2505.10565},
  year={2025}
}

@article{geiger2013vision,
  title={Vision meets robotics: The kitti dataset},
  author={Geiger, Andreas and Lenz, Philip and Stiller, Christoph and Urtasun, Raquel},
  journal={The international journal of robotics research},
  volume={32},
  number={11},
  pages={1231--1237},
  year={2013},
  publisher={Sage Publications, Sage UK: London, England}
}

\end{document}